\documentclass{midl} 

\usepackage{mwe} 
\usepackage{booktabs}
\usepackage{float}

\usepackage[most]{tcolorbox}

\newtcolorbox[auto counter]{promptbox}[2][]{
    enhanced,
    breakable,
    colback=gray!4,
    colframe=gray!50,
    colbacktitle=gray!15,
    coltitle=black,
    fonttitle=\bfseries,
    fontupper=\small,
    boxrule=0.5pt,
    arc=1mm,
    left=2mm,
    right=2mm,
    top=2mm,
    bottom=2mm,
    title={#2},
    #1
}

\newcommand{\std}[1]{{\scriptsize$\pm$#1}}

\makeatletter
\let\midl@orig@pstps\ps@jmlrtps
\renewcommand\ps@jmlrtps{\midl@orig@pstps\let\@oddhead\@empty\let\@evenhead\@empty}
\makeatother

\title[Detect and Mask]{Detect and Mask: A Model-Agnostic Pipeline for Artifact Robustness in H\&E Whole-Slide Images}

\midlauthor{
\Name{João D.S. Marques\midljointauthortext{Contributed equally}\nametag{$^{1}$}} \Email{joao.p.d.s.marques@tecnico.ulisboa.pt}\\ 
\Name{Ana Beatriz Vieira\midlotherjointauthor\nametag{$^{1}$}} \Email{anabeatrizvieira@tecnico.ulisboa.pt}\\
\Name{André Forjaz\nametag{$^{2}$}} \Email{aperei13@jh.edu}\\
\Name{Ashley Kiemen\nametag{$^{2}$}} \Email{kiemen@jhmi.edu}\\
\Name{Denis Wirtz\nametag{$^{2}$}} \Email{wirtz@jhu.edu}\\
\Name{Arlindo L. Oliveira\nametag{$^{1}$}} \Email{arlindo.oliveira@tecnico.ulisboa.pt}\\
\addr $^{1}$ INESC-ID/Instituto Superior Técnico, Lisbon, Portugal \\
\addr $^{2}$ Wirtz Lab, Johns Hopkins University, Baltimore, MD, USA}
\begin{document}

\maketitle

\begin{abstract}
Segmentation models are widely used in digital pathology, but they are usually trained on clean, curated data and can fail silently when whole-slide images (WSIs) contain artifacts such as tissue folds, pen markings, air bubbles or out-of-focus regions. Current practice either discards affected tiles, losing usable tissue, or retrains the downstream model on annotated artifacts, which requires substantial annotation effort and revalidation of deployed models. We propose \textit{Detect and Mask}, a model-agnostic pipeline that can be attached to an existing workflow without retraining the downstream model: a classifier flags tiles with artifacts, a segmentation model delineates the artifact regions at pixel level and these regions are masked before the tile reaches the base model. To train the pipeline, we build ArTCGAfact, a dataset of TCGA tiles with manually refined pixel-level artifact masks, and benchmark convolutional and pathology foundation models for artifact detection and segmentation. Although trained only on ArTCGAfact, the pipeline transfers to two unseen datasets. On one, it lowers the fraction of fold pixels that a frozen segmentation model reads as tissue from 82.9\% to 25.8\%, without degrading the rest of the segmentation. On the other, it reduces the nuclear-density error from 11.9\% to 6.8\%, close to that on clean images (6.6\%). We also show that the choice of fill matters.
\end{abstract}


\section{Introduction}

Whole-slide imaging (WSI) has become a standard practice in pathology, enabling labs to create and maintain large-scale digital workflows that, in some cases, may process thousands of different slides \cite{wsi_opinion_paper, Integrating_digital_pathology_into_clinical_practice}. Within these workflows, segmentation is a core task as it supports quantitative tissue measurements, quality control (QC), 3D reconstruction of tissue and the detection of abnormal regions \cite{kiemen_coda_2022}. However, histological slides can contain artifacts introduced during tissue processing, staining or digitization. Some of the most common are tissue folds, dark spots, pen markings, air bubbles and out-of-focus regions. For instance, in the Cancer Genome Atlas (TCGA), around 12\% of the digitized slides are affected by pen markings \cite{ink_marking_tcga}. 

Most segmentation models deployed in these pipelines are trained on clean, curated data, so their performance degrades substantially when they encounter artifacts \cite{adding_artificial_artifacts, wang_stress_stesting_under_artifacts}. Even worse is that these failures are often silent as the model may confidently misclassify these regions instead of flagging them \cite{borrecho2026}. The standard answer is to discard affected tiles, either by manual selection or quality classifiers \cite{histoQC, Review_devil_in_the_details}. Of course this removes artifacts, but at the cost of losing full tiles. Even if some labs can afford this data loss, the intact tissue in partially damaged tiles still holds useful information \cite{artifusion}. Another option is to annotate the artifacts and retrain the segmentation base model so that it becomes robust to them \cite{pathrob_2026}, but this adds substantial manual annotation effort, introduces extra classes, and requires revalidating a model that may already be deployed/in production. This is even more problematic in limited data settings. Moreover, there are not many publicly available artifact datasets for segmentation.

To address these gaps, we propose an artifact masking pipeline that can be attached to an existing segmentation workflow without retraining the downstream model. The pipeline first identifies tiles containing artifacts, then segments the artifact regions at pixel level and replaces them with a fill value, so that the downstream model only processes artifact-free tissue. This preserves the usable portion of partially damaged tiles and reduces errors when tile-level predictions are stitched back into slide-level maps.

Our main contributions are as follows:
\begin{itemize}
    \item Refinement and development of a public artifact dataset based on TCGA images, the ArTCGAfact dataset \cite{arTCGAfact_dataset};
    \item Development of a paired benchmark from the GlaS subset of Lizard, with and without synthetic artifacts, to measure the effect of artifacts on nuclear quantification; the generation procedure is described in Appendix~\ref{app:prompt_for_artifacts};
    \item Development of multiple classification and segmentation models for multiple artifacts detection and segmentation to build our \textit{Detect and Mask} pipeline;
    \item Study of the impact of our \textit{Detect and Mask} pipeline that can be attached to a segmentation workflow and enables the already trained base model to ignore artifacts.
\end{itemize}
Our code is available at \url{https://github.com/joaodsmarques/DetectAndMaskArtifacts}.

\section{Related Work}
Deep neural networks are sensitive to image corruptions: noise, blur and other common corruptions reduce the accuracy of classifiers trained on clean natural images~\citep{corroption_piora_redes_base_overall} and the same happens in digital pathology. In a benchmark by \citet{artefactos_pioram_diagnostico}, injecting nine types of common corruptions into pathology images roughly doubled the error of several networks. In a different setting, digitally reproduced histological artifacts, tested on six datasets from four institutions, showed that any artifact, depending on its severity, can lower the accuracy of a prostate cancer detection model~\citep{adding_artificial_artifacts}. Similarly, generated artifacts such as folds, marker lines and altered staining degrade both classification and segmentation models, and their effect is not always linear in severity~\citep{wang_stress_stesting_under_artifacts}. Pathology foundation models are also affected as all 20 models evaluated in PathoROB encode non-biological features, which can cause downstream diagnostic errors~\citep{pathrob_2026}. 

Several tools support quality control (QC) of WSIs by finding and excluding regions with artifacts. HistoQC~\citep{histoQC} uses hand-crafted image features to detect background, folds and out-of-focus regions and many deep learning methods are able to classify artifacts at tile level~\citep{historoi, artigo_mais_parecido_com_nosso, kanwal2024dkl}. In this setting, because a whole tile is labeled as artifact, these methods can discard clean tissue around small artifacts. Fewer methods segment artifacts at pixel level: separate models have been trained for tissue, blur, folds and pen markers~\citep{mumbay_uni_artifact_segmentation}, and ink markers alone have been segmented in TCGA, where about 12\% of slides contain them~\citep{ink_marking_tcga}. GrandQC ~\cite{grandqc} motivated this work. It segments seven classes with a single model and has been adapted for quantitative QC of a full day of routine biopsies~\citep{borrecho2026}. However, its artifact masks are not always reliable, and performance varies considerably across datasets~\citep{SlideGuard_Artifact_Detection_Benchmark}. SlideInspect follows a similar approach, combining pixel-level masks with slide-level quality metrics~\citep{slide_inspect}.

One reason for the small number of segmentation methods is the lack of public datasets with good pixel-level annotations. The largest we found is the set of masks released by GrandQC authors for TCGA~\citep{grandqc}. However, these masks were predicted by the GrandQC model rather than drawn by hand. An independent evaluation reported over-detection of folds and clean tissue classified as blur~\citep{smarttiling}, and a recent benchmark found that current QC tools reach an average Dice score of at most 0.6, with large differences between datasets~\citep{SlideGuard_Artifact_Detection_Benchmark}.

The work closest to ours is a pipeline that classifies patches and post-processes the predictions into coarse artifact masks~\citep{artigo_mais_parecido_com_nosso}. We instead segment artifacts at the pixel level, train on manually refined masks, and measure how masking changes the output of a frozen downstream model at inference.

An alternative to masking is to restore the tissue under the artifact. ArtiFusion~\citep{artifusion} and LatentArtiFusion~\citep{latent_artifusion} use diffusion models to fill artifact regions from the surrounding tissue. However, the true content under the artifact is unknown to these models, so the restored region is a plausible estimate rather than the actual tissue. InterpolAI~\citep{joshi_interpolai_2025} reduces this uncertainty by using neighbouring serial sections, as acquired in 3D reconstruction pipelines such as CODA~\citep{kiemen_coda_2022}, which contain the same structures a few micrometres apart. Such sections, however, are not available in most datasets. Without them, generative restoration may introduce structures that were never present, such as nuclei or glandular patterns, which a downstream model cannot distinguish from real tissue. Masking is more conservative: it removes information from the affected region and adds no tissue structure, although the fill value must be considered so that the downstream model does not read it as tissue.

Our work builds on \citet{benchmarking_artifact_segmentation_good}, who showed that several competitive solutions exist for both artifact detection and segmentation. More than proposing another detector or segmentation model, we focus on what an artifact masking pipeline brings to an existing workflow. We combine detection and segmentation into a single pipeline that masks artifacts before images reach the base model, so that, from the model's perspective, every input appears to be clean. As a result, a base model already deployed in a pathology segmentation workflow does not need to be retrained.

\section{Datasets}

As there are many artifact types and in order to simplify the task, we chose to focus on 5 common types defined by the GrandQC team \cite{grandqc}: fold, dark spot, edge and air bubbles (class Bubble refers to both), out-of-focus (OOF) and pen marker (PEN).

\subsection{ArTCGAfact: a refined subset of the GrandQC dataset}
\begin{figure}[!ht]
    \centering
    \includegraphics[width=1.0\linewidth]{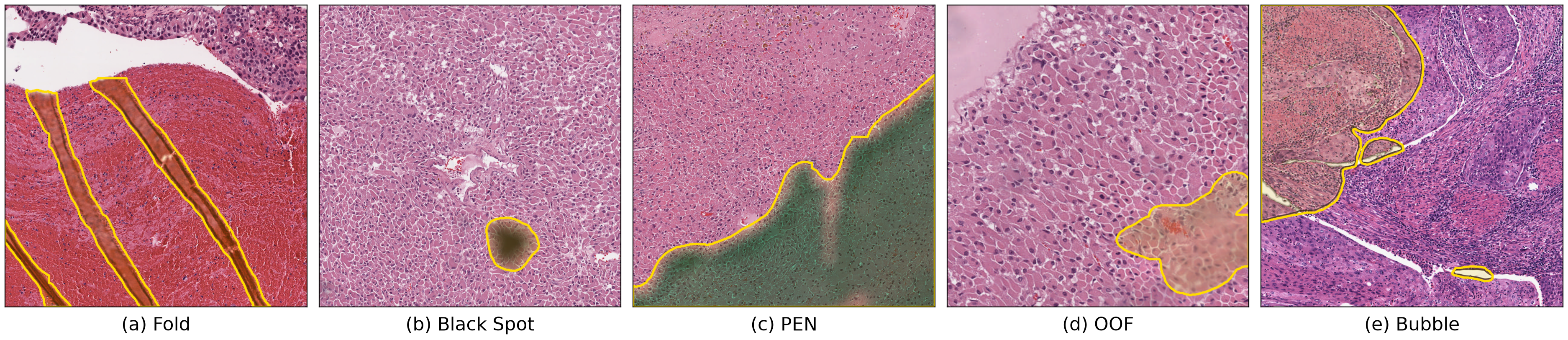}
    \caption{Examples for all classes from our ArTCGAfact dataset.}
    \label{fig:artifacts_TCGA}
\end{figure}

We started by using a subset from the dataset provided by GrandQC~\cite{grandqc}, which contains H\&E-stained slides from The Cancer Genome Atlas (TCGA). We used WSIs from three cohorts: adrenocortical carcinoma (ACC), bladder urothelial carcinoma (BLCA) and cervical squamous cell carcinoma and endocervical adenocarcinoma (CESC), scanned at 40X magnification (0.25\,$\mu$m/px). The masks were generated automatically by the GrandQC model at 1.5\,$\mu$m/px (7X) and contain seven classes (tissue, background, dark spot, bubble, fold, OOF and PEN). We downsampled the tiles from 40X and upsampled the GrandQC masks to 10X (1.0\,$\mu$m/px), the magnification used by our model, and split the WSIs into $1000\times1000$\ pixel tiles. Since some of the masks were inconsistent, our team manually refined them, creating a refined dataset - the ArTCGAfact dataset - comprising 529 tiles acquired from 9 different WSIs. Figure~\ref{fig:artifacts_TCGA} shows examples of the artifacts in the TCGA dataset.

Clean tissue accounts for more than 86\% of the pixels in the dataset, yet over 54\% of the tiles contain at least one artifact. A conventional QC pipeline would discard all of these tiles, losing a large amount of clean tissue to remove a small fraction of artifact pixels.

\subsection{InterpolAI dataset}

This private dataset was provided by the Wirtz Lab from Johns Hopkins University. It consists of 10 H\&E-stained WSIs of pancreatic tissue at 5$\times$ magnification (2\,$\mu$m/px). The WSIs were split into $1000\times1000$ pixel tiles, giving a total of 563 tiles with pixel-level annotations for eight classes: islet, epithelium, smooth muscle, fat, acinus, extracellular matrix (ECM), pancreatic intraepithelial neoplasia (PanIN), and a combined class for black, white and noise regions. 
This dataset contains several artifacts, such as OOF and dark spots, with tissue folds being the most common. Our team manually selected and annotated 83 tiles with artifacts to build an artifact test set (examples are shown in Appendix~\ref{app:interpolAI_data_examples}). This setup allows a base segmentation model to be trained on clean tiles and evaluated on tiles with artifacts.

\subsection{Lizard dataset with synthetic artifacts}

We use Lizard~\cite{Graham_2021_ICCV}, a colon H\&E nuclei segmentation dataset with images from five sources: GlaS, CRAG, CoNSeP, DigestPath and PanNuke. Images range from $337$ to $2175$ pixels per side and are converted to $512\times512$ tiles: larger images are divided into a regular grid, with the last row and column shifted to the image border, and smaller images are upscaled until the shorter side is $512$ pixels and center-cropped. We add synthetic artifacts (folds, PEN, OOF, air bubbles and dark spots) to 70\% of the tiles, as specified by the prompt in Appendix~\ref{app:prompt_for_artifacts}. To prevent data leakage, we restrict our evaluation strictly to the GlaS subset, which HoVer-NeXt held out as an out-of-distribution test set \cite{pmlr-v250-baumann24a}. The resulting inference-only benchmark consists of paired sets of 160 tiles (with and without synthetic artifacts) extracted from the 59 GlaS images. Some examples of the generated artifacts can be found in Appendix~\ref{app:fig_lizard_examples}.

\section{Methodology}
\begin{figure}[!ht]
    \centering
    \includegraphics[width=1.0\linewidth]{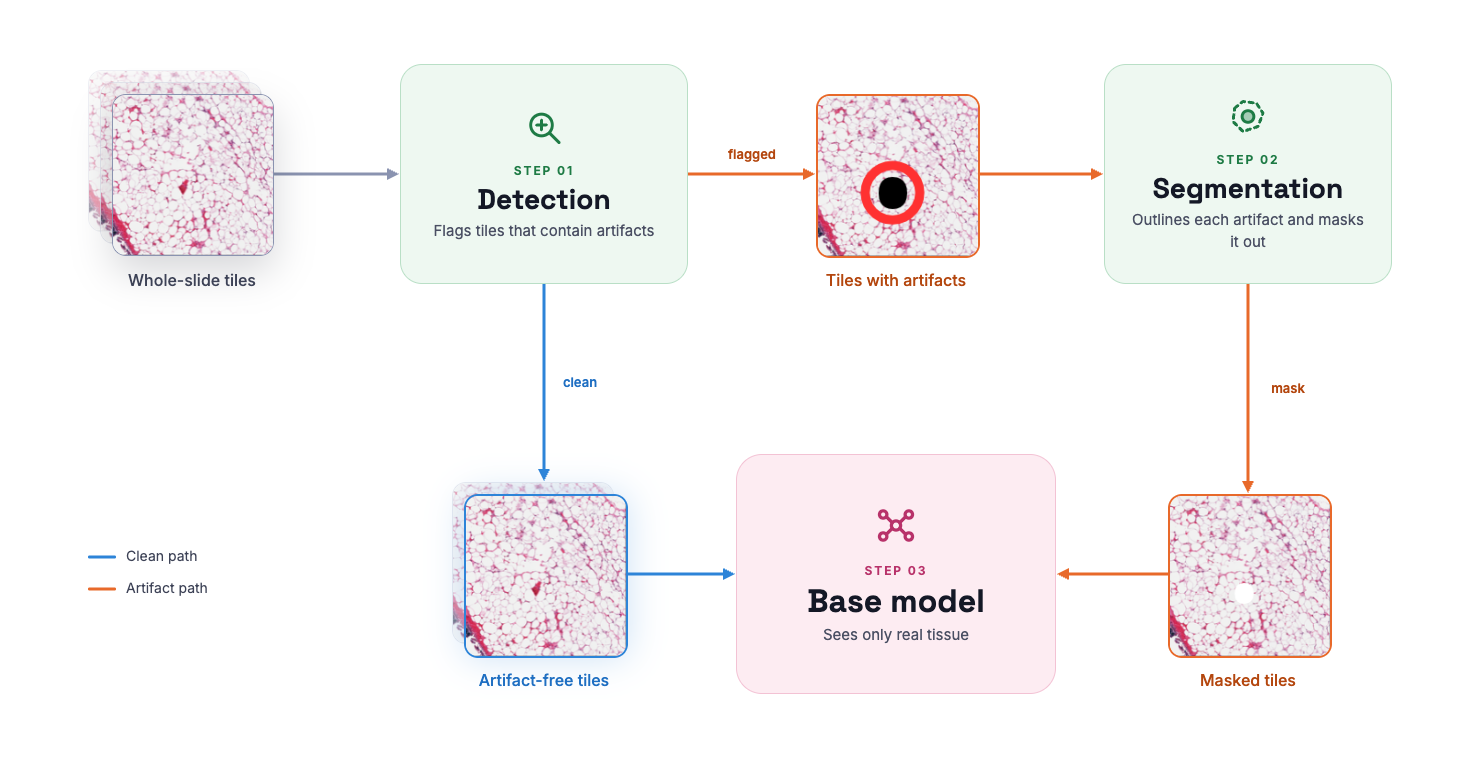}
    \caption{Overview of the \textit{Detect and Mask} pipeline.}
    \label{fig:full_pipeline}
\end{figure}

The goal of this work is to allow models already deployed in pathology H\&E workflows, trained on artifact-free data, to handle images with artifacts without losing performance on a given task. To this end, we developed the pipeline shown in Figure~\ref{fig:full_pipeline}.

The pipeline has two stages. First, a detection model identifies which of the tiles to be sent to the base model contain artifacts. Tiles classified as clean are passed directly to the base model. Second, a segmentation model segments the tiles flagged as containing artifacts into 7 classes: tissue, background, dark spot, bubble, fold, OOF and PEN. The pixels from the input tile assigned to an artifact class by the segmentation model are then replaced with a different value, ranging from a fixed color (e.g. black or white) to the mean of the background pixel values of the tile. As a result, the base model only receives clean or masked tiles.

The pipeline can be run online, processing each tile at inference time before it reaches the base model, or offline, processing a full dataset in advance. 

\section{Experiments}
\label{sec:experiments}

We structure our evaluation around three setups:
(i) \textbf{\textit{artifact detection}}, where we train and evaluate binary classification models for detecting tiles with artifacts;
(ii) \textbf{\textit{artifact segmentation}}, where we train and compare segmentation models for multi-class artifact segmentation; and
(iii) \textbf{\textit{full pipeline evaluation}}, where we combine detection and segmentation and measure whether masking the artifacts preserves the performance of the base model on a given task. This last setup is divided into two studies: the InterpolAI study and the GlaS study.

\subsection{Implementation details}
 Hyperparameters were optimized using Optuna \cite{akiba2019optuna} across 100 trials with median pruning over a 30 epoch limit, maximizing the validation Dice score (segmentation) or AUC (classification). All model variants were initialized directly from the ImageNet pre-trained weights, except for UNI2-h and Virchow2, which were initialized with their official pretrained weights \citep{uni2_paper,zimmermann2024virchow2scalingselfsupervisedmixed}. 

All models were trained for 50 epochs using a batch size of 8, weight decay of $1 \times 10^{-4}$ and a cosine learning rate scheduler across four 32\,GB NVIDIA V100 GPUs installed on a Dell PowerEdge C4140 server. The quality of each architecture is evaluated mainly via AUC for classification and the Dice similarity coefficient for segmentation. Hyperparameters used for each model and their FLOPs and size are presented in Appendix~\ref{app:hyperparameters}.

During training, each $1000\times1000$\,px tile was randomly augmented every time it was loaded, so the model saw a different version of it at every epoch. Each tile was randomly flipped horizontally and vertically and rotated by an angle of up to $90^\circ$, with the empty corners left by the rotation filled with the background color. A random $512\times512$\,px patch, matching the input size of all models, was then cropped from the augmented tile. To simulate variability in staining and scanning, we changed the brightness and contrast of the patch and applied one of three color transforms: hue, saturation and value shift, a color jitter, or an RGB channel shift. No augmentation was used at validation and test time, where each tile was split into four $512\times512$\,px patches, one starting from each corner. All patches were normalized with the ImageNet mean and standard deviation. Regarding data splits, we evaluated on ArTCGAfact via 5-fold cross-validation, with the 9 WSIs split into folds at slide level, so that no WSI contributes tiles to both training and testing. For InterpolAI, we used fixed training, validation and test splits, and on Lizard, evaluation was restricted to the GlaS pairs.

\subsection{Detection task}

We trained several models on the binary detection task, which consists of deciding whether a tile contains artifacts or not. We present the results in Table~\ref{tab:detection}. We can see that models like the ResNet and EfficientNet \citep{resnet, efficientnet} reached an AUC close to that of the foundation models. The difference only becomes visible in the F1-score, where EfficientNet-B4 matches UNI2-h and ResNet falls behind, and even then it is comparable to the variation across folds. ResNet-50 trades recall for precision: it has the highest precision (96.3\%) but the lowest recall. UNI2-h and Virchow2 were trained using full fine-tuning.

\begin{table}[!ht]
    \centering
    \caption{Artifact detection performance, reported as mean\,$\pm$\,std over 5 folds. Best mean values in bold.}
    \label{tab:detection}
    \small
    \begin{tabular}{llcccc}
        \toprule
        Model & Backbone & AUC (\%) & F1-score (\%) & Precision (\%) & Recall (\%) \\
        \midrule
        EfficientNet & B4 & 99.1\std{0.4} & 94.3\std{1.1} & 95.2\std{2.3} & 93.5\std{1.2} \\
         & B5 & 99.0\std{0.4} & 92.2\std{2.1} & 93.7\std{5.8} & 91.2\std{5.6} \\
        \midrule
        ResNet & ResNet50 & 98.5\std{0.6} & 92.1\std{1.4} & \textbf{96.3}\std{1.5} & 88.4\std{3.6} \\
         & ResNet101 & 98.8\std{0.4} & 93.6\std{1.3} & \textbf{96.3}\std{1.0} & 91.2\std{2.6} \\
        \midrule
        UNI2-h & ViT-H/14 & \textbf{99.2}\std{0.3} & 94.1\std{0.5} & 94.9\std{2.4} & 93.5\std{2.1} \\
        \midrule
        Virchow2 & ViT-H/14 & 99.1\std{0.5} & \textbf{95.3}\std{1.3} & 95.1\std{2.8} & \textbf{95.5}\std{2.9} \\
        \bottomrule
    \end{tabular}
\end{table}

In Appendix~\ref{app:grad-cam}, we present Grad-CAM results to show where the detection models attend in tiles with artifacts.

\subsection{Segmentation task}
\label{sec:segmentation}
We trained several models for artifact segmentation on the ArTCGAfact dataset. As widely used baselines, we selected DeepLabV3+ \citep{deeplab} and SegFormer \citep{segformer}. We also included EfficientUNet++ \citep{efficientunet++_joao_silva}, a model used for segmenting thin coronary vessels and therefore well suited to thin, small structures such as folds. Finally, as larger, pathology-specific alternatives, we used UNI2-h \citep{uni2_paper} and Virchow2 \citep{zimmermann2024virchow2scalingselfsupervisedmixed} as encoders, each paired with a lightweight UPerNet decoder \citep{upernet_lightweight_decoder}.
SegFormer B5 achieves the highest Dice, closely followed by UNI2-h and Virchow2. However, the two foundation models obtain a much lower HD95 than SegFormer B5, which suggests that they produce fewer missed regions far from the true artifact boundaries.

Although all global metrics are high, they are macro averages and therefore hide differences between classes. As shown in Appendix~\ref{app:segmentation_results_per_class}, the classes vary considerably in difficulty. Tissue and pen marker are segmented almost perfectly by every model, whereas OOF is the hardest class for all of them, likely because its boundaries are gradual rather than sharp. The foundation models gain the most on folds, where both outperform every baseline, and UNI2-h also achieves the best OOF score.

\begin{table}[!ht]
    \centering
    \caption{Overall segmentation performance, macro-averaged over classes (excluding background) and reported as mean\,$\pm$\,std over 5 folds.}
    \label{tab:segmentation}
    \small
    \begin{tabular}{llcccc}
        \toprule
        Model & Backbone & Dice (\%) $\uparrow$ & HD95 (px) $\downarrow$ & Precision (\%) $\uparrow$ & Recall (\%) $\uparrow$ \\
        \midrule
        EffUNet++ & B4 & 78.5\std{2.3} & 330\std{34} & 81.8\std{3.6} & 76.5\std{2.6} \\
         & B5 & 78.2\std{2.4} & 309\std{24} & 80.8\std{2.2} & 76.5\std{2.9} \\
        \midrule
        SegFormer & MIT-B4 & 78.7\std{2.8} & 273\std{16} & 80.7\std{3.1} & 77.4\std{2.4} \\
         & MIT-B5 & \textbf{80.0}\std{2.9} & 292\std{27} & 81.7\std{4.6} & \textbf{79.1}\std{1.7} \\
        \midrule
        DeepLabV3+ & ResNet50 & 78.2\std{3.3} & 248\std{29} & 79.4\std{5.8} & 77.9\std{1.5} \\
         & ResNet101 & 77.2\std{2.5} & 263\std{30} & 79.4\std{1.6} & 76.2\std{3.1} \\
        \midrule
        UNI2-h & ViT-H/14 & 79.7\std{1.4} & 225\std{21} & \textbf{82.1}\std{1.8} & 77.9\std{1.0} \\
        \midrule
        Virchow2 & ViT-H/14 & 79.8\std{1.7} & \textbf{221}\std{17} & 81.6\std{1.3} & 78.6\std{1.9} \\
        \bottomrule
    \end{tabular}
\end{table}

\subsection{InterpolAI study}
\label{sec:interpolAI_study}

We trained a DeepLabV3+ model with a ResNet50 encoder, a common choice in pathology workflows, on the clean InterpolAI tiles only. We then tested it on tiles with artifacts, with and without our \textit{Detect and Mask} pipeline, to measure whether the pipeline makes the base model more robust to folds. We evaluated two pipeline configurations: a lightweight one (EfficientNet-B4 + SegFormer B5) and a foundation-model one (UNI2-h). We chose UNI2-h over Virchow2 because Virchow2 removes a similar fraction of folds but masks about 27\% more healthy tissue, improving fewer tiles and worsening more. We also compare against the GrandQC segmentation model \citep{grandqc}. We compare three ways of filling the detected regions: white (255), the mean background color of the tile, and black. Other fills tested with the ground-truth fold masks (background texture, noise, blurring, halos and inpainting) gave no improvement over these.

\begin{table}[!ht]
    \centering
    \caption{Effect of filling the detected folds with white, the background color or black before downstream segmentation. Folds removed: fraction of folds removed by the detector. Folds read as tissue: fraction of folds that the base model segments as one of the tissue classes. Dice and precision are averaged over the tissue classes.}
    \label{tab:interpolai_pipeline_results}
    \setlength{\tabcolsep}{4pt}
    \small
    \begin{tabular}{llcccc}
        \toprule
        Pipeline & Filling & Folds& Folds read  & Dice $\uparrow$ & Precision $\uparrow$ \\
        & & removed $\uparrow$ & as tissue $\downarrow$ &  &  \\
        \midrule
        No pipeline & - & 0\% & 82.9\% & 0.683 & 0.681 \\
        \midrule
        UNI2-h + UNI2-h & White (255) & \textbf{73\%} & 36.3\% & 0.682 & 0.682 \\
         & Background & \textbf{73\%} & 35.4\% & 0.682 & 0.683 \\
         & Black & \textbf{73\%} & \textbf{25.8\%} & 0.688 & 0.695 \\
        \midrule
        EfficientNet-B4 + SegFormer B5 & White (255) & 30\% & 61.7\% & 0.686 & 0.694 \\
         & Background & 30\% & 61.2\% & 0.687 & 0.695 \\
         & Black & 30\% & 57.4\% & \textbf{0.689} & \textbf{0.699} \\
        \midrule
        GrandQC & White (255) & 61\% & 41.0\% & 0.683 & 0.690 \\
        & Background & 61\% & 40.3\% & 0.684 & 0.692 \\
        & Black & 61\% & 34.9\% & 0.688 & 0.694 \\
        \midrule
        Ground Truth & Black & 100\% & 4.0\% & 0.693 & 0.723 \\
        \bottomrule
    \end{tabular}
\end{table}

Without the pipeline, the base model labels 82.9\% of fold pixels as tissue (Table~\ref{tab:interpolai_pipeline_results}). Filling the folds detected by UNI2-h with black lowers this to 25.8\%, against 34.9\% with GrandQC, 57.4\% with the lightweight pipeline and 4.0\% with ground-truth (GT) folds. Black is the best filling in every case: with white or background fills, the base model mistakes the filled regions for fat, which also appears bright and empty.

Global Dice and precision barely change (+0.005 Dice with UNI2-h), and even GT folds reach only 0.693, because folds cover on average only 1.7\% of the pixels. The pipeline therefore removes the fold-induced error without degrading the rest of the segmentation. The slightly higher Dice and precision of the lightweight pipeline reflect its more conservative masking, as it removes less than half as many folds (30\% vs.\ 73\%). It remains a fast alternative with almost no negative effects. The main limitation of UNI2-h is recall: it detects only about 73\% of the folds, and the gap to GT folds (25.8\% vs.\ 4.0\%) is the remaining margin for improvement.

\begin{figure}[!ht]
    \centering
    \includegraphics[width=0.9\linewidth]{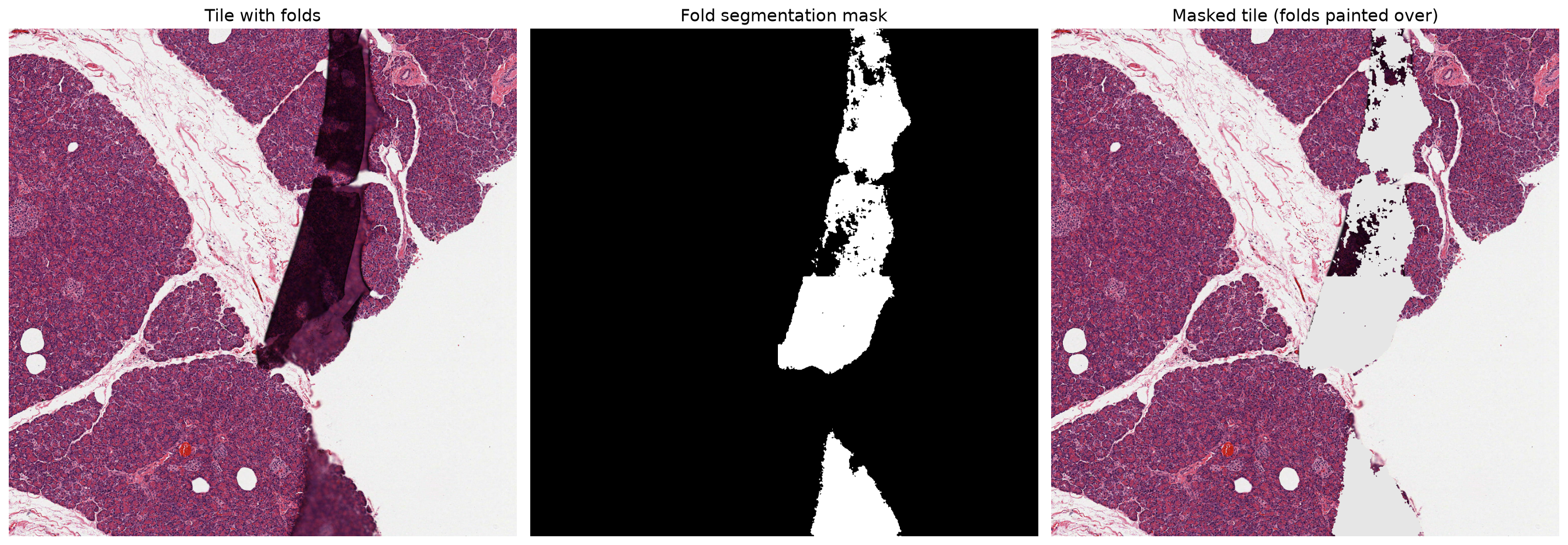}
    \caption{\textit{Detect and Mask} pipeline effect using UNI2-h for detection and segmentation and with background filling.}
    \label{fig:pipeline_working_Example}
\end{figure}

Figure~\ref{fig:pipeline_working_Example} shows the transformations that our pipeline applies to a tile so that the base model ignores the artifacts. 

\subsection{GlaS study}
Segmentation metrics (reported in Appendix~\ref{app:segmentation_glas}) do not capture how artifacts affect the quantitative measures used in computational pathology. Many of these, such as cellularity or tumor-infiltrating lymphocytes per mm\textsuperscript{2}, rely on nuclear density, $D = N/A$, where $N$ is the number of nuclei and $A$ the analysed tissue area. Motivated by evidence that immune-cell density predicts outcome in colorectal cancer \citep{galon2006}, we used $D$ to test whether the pipeline improves quantification. Since a nuclei detector cannot see through an artifact, it counts the covered region as tissue without cells and underestimates $D$. The pipeline does not recover these hidden nuclei, but it can exclude the region from $A$.

Nuclei were detected with HoVer-NeXt~\citep{pmlr-v250-baumann24a}, trained on Lizard without the GlaS subset, and evaluated on GlaS tiles with synthetic artifacts. The reference density was the number of annotated nuclei divided by the tile area. Without the pipeline, all detected nuclei were divided by the tile area. With the pipeline, only nuclei outside the mask $M$ were counted and divided by the unmasked area, $D = N_{\bar{M}}/A_{\bar{M}}$.

\begin{table}[!ht]
    \centering
    \caption{Nuclear density on GlaS tiles with synthetic artifacts. Error is the absolute relative difference to the reference density and bias the signed difference.}
    \label{tab:density}
    \begin{tabular}{lcc}
        \toprule
        Configuration & Error (\%) & Bias (\%) \\
        \midrule
        Clean image (reference)         & 6.6  & $-5.1$  \\
        Raw (artifacts, no pipeline)    & 11.9 & $-11.2$ \\
        UNI2-h, black filling       & \textbf{6.8} & $\mathbf{-4.8}$ \\
        EfficientNet-B4 + SegFormer B5, black filling           & 7.9  & $-6.6$  \\
        Ground Truth, black filling   & 6.4  & $-4.5$  \\
        \bottomrule
    \end{tabular}
\end{table}

With the UNI2-h mask, the pipeline reduced the error from 11.9\% to 6.8\% ($-5.1$ percentage points), close to that on clean images (6.6\%) and with the GT mask (6.4\%) (Table~\ref{tab:density}). Its bias ($-4.8\%$) also matched that on clean images ($-5.1\%$), and tiles without artifacts were not affected. To check that the gain does not come only from excluding area, we shifted the mask by 256~px, keeping the excluded area but placing it in the wrong location. The error then rose to 13.0\% ($+1.1$ points), so the gain depends on where the mask is. The pipeline does not recover hidden nuclei or correct cell-type proportions, and it assumes that the density under the mask equals that of the rest of the tile.

\section{Conclusion}

Although the detector and segmenter were trained only on ArTCGAfact, \textit{Detect and Mask} transferred at inference to two unseen datasets with different tissues and resolutions. It removed most of the fold-induced error of a frozen segmentation model and brought nuclear-density estimates back to clean-image levels, without degrading the rest of the analysis. UNI2-h gave the most reliable masks, while lighter models remain a fast alternative.

Two findings matter for deployment. First, the detector did not filter segmentation false positives: with a tuned threshold, the segmentation model alone performs equally well (Appendix~\ref{app:thres_sweep}), so the detector mainly saves computation on clean tiles in the lightweight pipeline. Second, the fill must not resemble any class of the downstream task (e.g. white can be read as fat). Relabelling the downstream prediction inside the mask avoids this, but corrects the output rather than the input.

\textbf{Limitations.} The detector and segmenter were trained on 9 WSIs from three TCGA cohorts and the ground-truth artifact masks are imperfect. On real data, the downstream effect was measured only for folds, and the GlaS study relies on synthetic artifacts, which may be easier to segment than real ones. All experiments used H\&E-stained slides, and new datasets may require fine-tuning on a few target-domain examples.

\clearpage  
\midlacknowledgments{This work was supported by national funds through Fundação para a Ciência e a Tecnologia, I.P. (FCT) under projects UID/50021/2025 (\url{http://doi.org/10.54499/UID/50021/2025}) and UID/PRR/50021/2025 (\url{http://doi.org/10.54499/UID/PRR/50021/2025}). The results presented here are partly based upon data generated by the TCGA Research Network (\url{https://www.cancer.gov/tcga}).}

\bibliography{midl-samplebibliography}

\newpage
\appendix

\section{Visual examples from the used datasets}
\label{app:visual_examples_datasets}
This appendix shows representative examples from the datasets used in this work. The goal is to give a sense of what the artifacts look like, how much they vary, and how they were annotated. For the InterpolAI dataset, the original images already contain fold artifacts, and the yellow contours outline the folds. For the GlaS subset of the Lizard dataset, the artifacts were generated synthetically, so each example shows the clean original image, the same image with the artifact added, and the corresponding artifact segmentation.

\subsection{InterpolAI examples}
\label{app:interpolAI_data_examples}
\begin{figure}[H]
    \centering
    \includegraphics[width=1.0\linewidth]{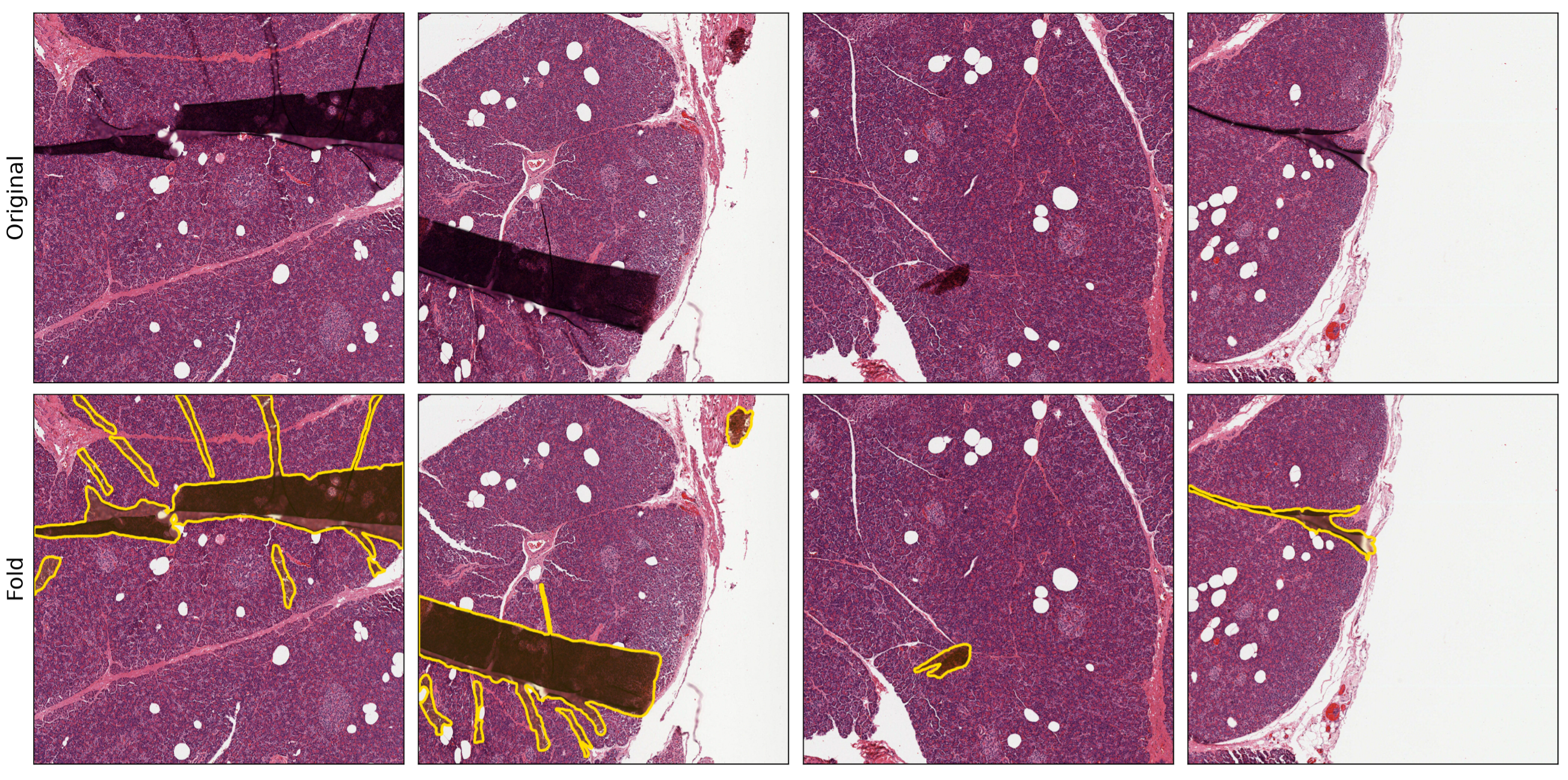}
    \caption{Examples of tissue folds in the InterpolAI pancreas dataset. Top row: original images, which already contain fold artifacts. Bottom row: the same images with the folds outlined in yellow.}
    \label{fig:interpolAI_Examples}
\end{figure}

\newpage

\subsection{GlaS subset examples}
\label{app:fig_lizard_examples}
\begin{figure}[H]
    \centering
    \includegraphics[width=1.0\linewidth]{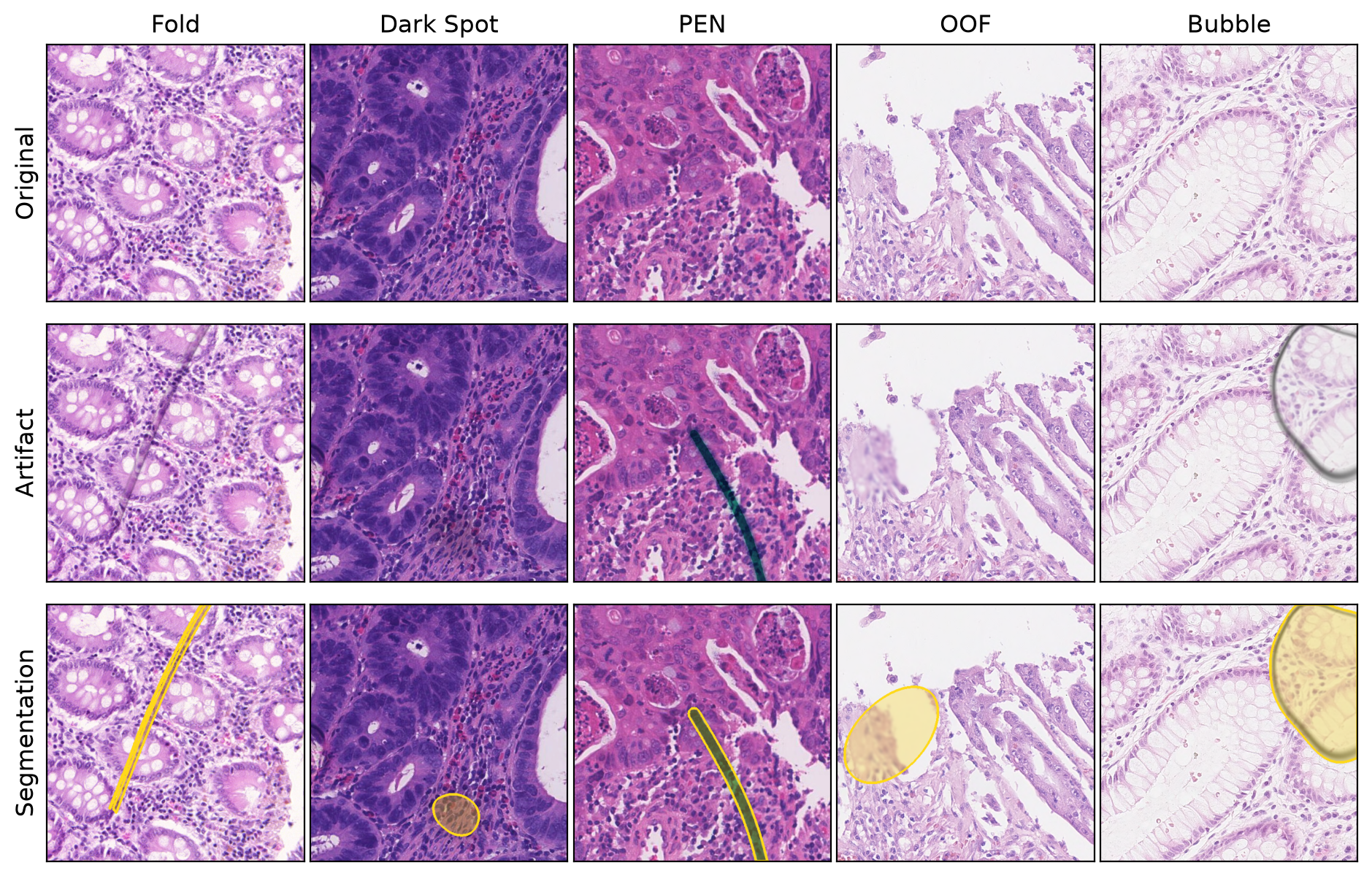}
    \caption{Examples of the five synthetic artifact types generated on the GlaS subset of the Lizard dataset. Top row: original image without artifacts. Middle row: the same image with the synthetic artifact added. Bottom row: the artifact segmentation outlined in yellow.}
    \label{fig:glas_examples}
\end{figure}

\section{Grad-CAM for detection models}
\label{app:grad-cam}
\begin{figure}[H]
    \centering
    \includegraphics[width=1.0\linewidth]{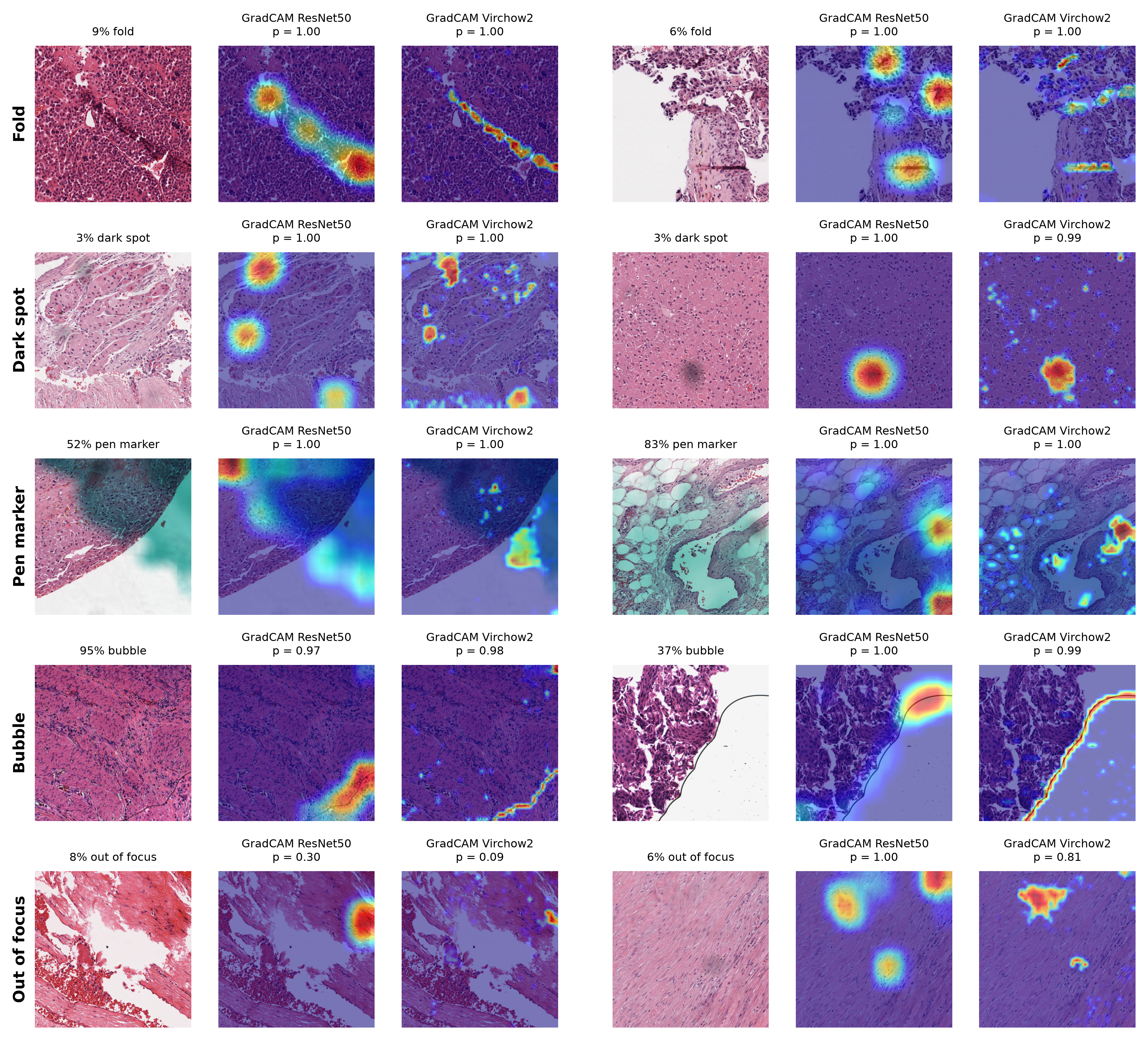}
    \caption{Grad-CAM maps of the ResNet50 and Virchow2 detectors for two tiles per artifact type. Titles give the fraction of the tile covered by the artifact and the predicted probability $p$.}
    \label{fig:GradCAM}
\end{figure}

To check which image regions lead to the artifact detection, we computed Grad-CAM~\cite{Selvaraju_2019} using the \textit{pytorch-grad-cam} library for the ResNet50 and Virchow2 detectors (a weaker and a stronger model). Figure~\ref{fig:GradCAM} shows two tiles for each artifact type, with the fraction of the tile covered by the artifact and the predicted probability $p$ for that example.

For folds, dark spots and bubbles, both models focus on the artifact. The ResNet50 maps are coarse and cover the artifact as a few large blobs, while the Virchow2 maps follow its shape more closely, such as the line of a fold or the border of a bubble. For pen marks, the maps cover only part of the marked area and mostly highlight its edges. Out-of-focus regions are the most difficult case. In the first example of OOF, both models miss the artifact ($p = 0.30$ and $0.09$), and in the second they detect it but the activation is spread over several regions of the tile. This agrees with out-of-focus being the hardest artifact type to localize.


\section{Hyperparameter tuning for classification and segmentation}
\label{app:hyperparameters}
Tables~\ref{tab:detection_complexity} and~\ref{tab:segmentation_complexity} list the training learning rates and the computational cost of all detection and segmentation models. The learning rate was tuned separately for each model. The pathology foundation models (UNI2-h and Virchow2) were trained with two learning rates: a higher one for the newly initialized classification head or UPerNet decoder, and a lower one for the pretrained encoder, so that fine-tuning does not overwrite the pretrained representations.

For each model, we also report the number of parameters and the number of floating-point operations (FLOPs) needed to process one $1000 \times 1000$ tile. This shows what each architecture costs at inference time. The foundation models are much more expensive than the CNN-based models. For detection, they have about 8 to 35 times more parameters and need about 25 to 130 times more FLOPs per tile. For segmentation, they have about 15 to 40 times more parameters and need about 14 to 82 times more FLOPs. This cost should be weighed against the performance differences reported in the main text and in Appendix~\ref{app:segmentation_results_per_class}.

\begin{table}[H]
    \centering
    \caption{Detection models: learning rate used for training, number of parameters and computational cost. FLOPs are for one $1000 \times 1000$ tile, processed as four overlapping $512 \times 512$ crops. For UNI2-h and Virchow2 the learning rate is given for the classification head / pretrained encoder.}
    \label{tab:detection_complexity}
    \setlength{\tabcolsep}{6pt}
    \small
    \begin{tabular}{lccc}
        \toprule
        Model & Learning rate & Parameters (M) & GFLOPs / tile \\
        \midrule
        UNI2-h          & $10^{-3}$ / $10^{-5}$ & 681.4 & 8107.6 \\
        Virchow2        & $10^{-3}$ / $10^{-5}$ & 631.2 & 7668.6 \\
        \midrule
        EfficientNet-B4 & $8 \times 10^{-4}$ & 17.6 & 62.7 \\
        EfficientNet-B5 & $8 \times 10^{-4}$ & 28.3 & 98.2 \\
        ResNet50        & $5 \times 10^{-5}$ & 23.5 & 170.8 \\
        ResNet101       & $5 \times 10^{-5}$ & 42.5 & 326.0 \\
        \bottomrule
    \end{tabular}
\end{table}

\begin{table}[H]
    \centering
    \caption{Artifact segmentation models: learning rate used for training, number of parameters and computational cost. FLOPs are for one $1000 \times 1000$ tile, processed as four overlapping $512 \times 512$ crops. For UNI2-h and Virchow2 the learning rate is given for the UPerNet decoder / pretrained encoder.}
    \label{tab:segmentation_complexity}
    \setlength{\tabcolsep}{6pt}
    \small
    \begin{tabular}{lccc}
        \toprule
        Model & Learning rate & Parameters (M) & GFLOPs / tile \\
        \midrule
        UNI2-h + UPerNet          & $10^{-3}$ / $10^{-5}$ & 700.8 & 8765.9 \\
        Virchow2 + UPerNet        & $10^{-3}$ / $10^{-5}$ & 648.3 & 8301.3 \\
        \midrule
        SegFormer (MiT-B4)       & $2 \times 10^{-4}$   & 61.4 & 466 \\
        SegFormer (MiT-B5)       & $2 \times 10^{-4}$   & 82 & 594 \\
        EfficientUNet++ (EfficientNet-B4) & $3 \times 10^{-4}$ & 20.3 & 106.6 \\
        EfficientUNet++ (EfficientNet-B5) & $3 \times 10^{-4}$ & 31.6 & 148.4 \\
        DeepLabV3+ (ResNet50)             & $9 \times 10^{-5}$ & 26.7 & 292.7 \\
        DeepLabV3+ (ResNet101)            & $9 \times 10^{-5}$ & 45.7 & 447.8 \\
        \bottomrule
    \end{tabular}
\end{table}

\section{Segmentation results per class}
\label{app:segmentation_results_per_class}
This appendix reports the per-class segmentation performance of all evaluated models in ArTCGAfact dataset, complementing the aggregated results in the main text. Table~\ref{tab:dice_per_class} gives the Dice score for each class as the mean and standard deviation over five folds.

\begin{table}[H]
    \centering
    \caption{Per-class Dice (\%) for artifact segmentation, reported as mean\,$\pm$\,std over 5 folds. Best mean values in bold.}
    \label{tab:dice_per_class}
    \setlength{\tabcolsep}{4pt}
    \small
    \begin{tabular}{llcccccc}
        \toprule
        Model & Backbone & Tissue & Fold & Dark spot & Pen & Bubble & OOF \\
        \midrule
        EffUNet++ & B4 & 98.3\std{0.6} & 80.2\std{3.1} & 62.2\std{3.2} & 97.4\std{1.1} & 80.2\std{7.7} & 52.7\std{8.5} \\
         & B5 & 98.5\std{0.4} & 80.7\std{4.5} & 62.9\std{2.5} & 97.5\std{0.9} & 81.7\std{6.9} & 48.1\std{8.6} \\
        \midrule
        SegFormer & B4 & 98.5\std{0.4} & 80.3\std{3.1} & 63.3\std{4.5} & 97.5\std{0.8} & 82.9\std{7.4} & 49.5\std{11.1} \\
         & B5 & \textbf{98.6}\std{0.4} & 80.9\std{3.8} & \textbf{66.2}\std{4.6} & 97.6\std{0.6} & \textbf{85.0}\std{7.0} & 51.9\std{10.5} \\
        \midrule
        DeepLabV3+ & ResNet50 & 98.4\std{0.6} & 77.7\std{4.5} & 64.4\std{6.1} & \textbf{97.7}\std{0.4} & 81.4\std{7.9} & 49.7\std{10.4} \\
         & ResNet101 & 98.4\std{0.4} & 79.0\std{2.9} & 63.9\std{3.2} & 97.5\std{0.4} & 78.6\std{3.8} & 45.7\std{9.6} \\
        \midrule
        UNI2-h & ViT-H/14 & 98.4\std{0.3} & 82.6\std{4.3} & 63.5\std{3.8} & 97.5\std{0.4} & 80.9\std{3.7} & \textbf{55.2}\std{3.4} \\
        \midrule
        Virchow2 & ViT-H/14 & 98.5\std{0.4} & \textbf{83.0}\std{3.7} & 65.1\std{5.2} & 97.6\std{0.3} & 82.4\std{5.1} & 52.4\std{5.2} \\
        \bottomrule
    \end{tabular}
\end{table}

Classes with distinctive appearance, such as tissue and pen marks, are segmented almost perfectly by every model (above 97\% Dice). Differences between models are within one percentage point, so these classes do not separate the architectures. Most of the variation comes from the harder artifact classes. For folds, the pathology foundation models do best, with Virchow2 (83.0\%) and UNI2-h (82.6\%) ahead of the CNN and SegFormer models. SegFormer-B5 gives the best results for dark spots (66.2\%) and bubbles (85.0\%). Out-of-focus regions are the hardest class for every model, with Dice between 45.7\% and 55.2\%. UNI2-h scores highest on this class. On out-of-focus regions, the two foundation models also vary much less between folds (standard deviation of 3.4 and 5.2) than the other models (8.5 to 11.1).

\section{Segmentation results in GlaS set}
\label{app:segmentation_glas}
We compared UNI2-h with GrandQC on the GlaS set, using the same 5 folds as in the main experiments. To match the resolution of the GrandQC 5$\times$ model (2\,\textmu m/px), we downsampled the GlaS tiles (20$\times$, 0.5\,\textmu m/px) by a factor of four, from 512$\times$512 to 128$\times$128 pixels. The predicted masks were then upsampled back to 512$\times$512 with nearest-neighbour interpolation for evaluation. In contrast, the InterpolAI tiles are already at 5$\times$ (2\,\textmu m/px), so GrandQC was applied there at its native resolution without resampling. Table~\ref{tab:segmentation_glas} reports the overall performance and Table~\ref{tab:dice_per_class_glas} the Dice per class.

\begin{table}[!ht]
    \centering
    \caption{Overall segmentation performance in GlaS set, macro-averaged over classes (excluding background) and reported as mean\,$\pm$\,std over 5 folds.}
    \label{tab:segmentation_glas}
    \small
    \begin{tabular}{lccccc}
        \toprule
        Model & Backbone & Dice (\%) $\uparrow$ & HD95 (px) $\downarrow$ & Precision (\%) $\uparrow$ & Recall (\%) $\uparrow$ \\
        \midrule
        UNI2-h & ViT-H/14 & 76.4 ± 1.1 & 307.4 ± 12.6 & 68.9 ± 1.4 & 87.8 ± 1.6 \\
        GrandQC & --- & 46.7 ± 2.7 & 448.5 ± 8.8 & 52.1 ± 7.2 & 52.2 ± 1.6 \\
        \bottomrule
    \end{tabular}
\end{table}

\begin{table}[!ht]
    \centering
    \caption{Per-class Dice (\%) for artifact segmentation in GlaS set, reported as mean\,$\pm$\,std over 5 folds. Best mean values in bold.}
    \label{tab:dice_per_class_glas}
    \setlength{\tabcolsep}{4pt}
    \small
    \begin{tabular}{lccccccc}
        \toprule
        Model & Backbone & Tissue & Fold & Dark spot & Pen & Bubble & OOF \\
        \midrule
        UNI2-h & ViT-H/14 & 98.5 ± 0.0 & 61.0 ± 2.6 & 64.7 ± 2.4 & 79.3 ± 1.9 & 73.6 ± 6.5 & 81.2 ± 1.7 \\
        GrandQC & --- & 96.7 ± 0.7 & 25.0 ± 3.4 & 39.9 ± 9.7 & 0.9 ± 1.1 & 62.8 ± 12.5 & 55.0 ± 10.7 \\
        \bottomrule
    \end{tabular}
\end{table}

UNI2-h outperforms GrandQC on every metric (Table~\ref{tab:segmentation_glas}), with a macro Dice of 76.4\% against 46.7\% and a lower HD95 (307.4 vs.\ 448.5 px). The largest gap is in recall (87.8\% vs.\ 52.2\%): GrandQC misses about half of the artifact pixels. The recall of UNI2-h is higher than its precision (87.8\% vs.\ 68.9\%), which shows that it tends to over-segment artifacts rather than miss them. For a \textit{Detect and Mask} pipeline, this is the less harmful error, since masking some extra tissue has little effect on downstream segmentation (Section~\ref{sec:interpolAI_study}).

Per class (Table~\ref{tab:dice_per_class_glas}), both models segment tissue well (98.5\% and 96.7\%), so the difference comes from the artifacts. UNI2-h is better on all five artifact classes. The gap is largest for pen marks (79.3\% vs.\ 0.9\%), where GrandQC fails almost completely, and for folds (61.0\% vs.\ 25.0\%). It is smallest for air bubbles (73.6\% vs.\ 62.8\%). GrandQC is also less stable across folds, with standard deviations up to 12.5 points for bubbles and around 10 points for dark spots and out-of-focus regions, against at most 6.5 points for UNI2-h.

\section{Threshold sweep for segmentation}
\label{app:thres_sweep}
\begin{figure}[H]
    \centering
    \includegraphics[width=\linewidth]{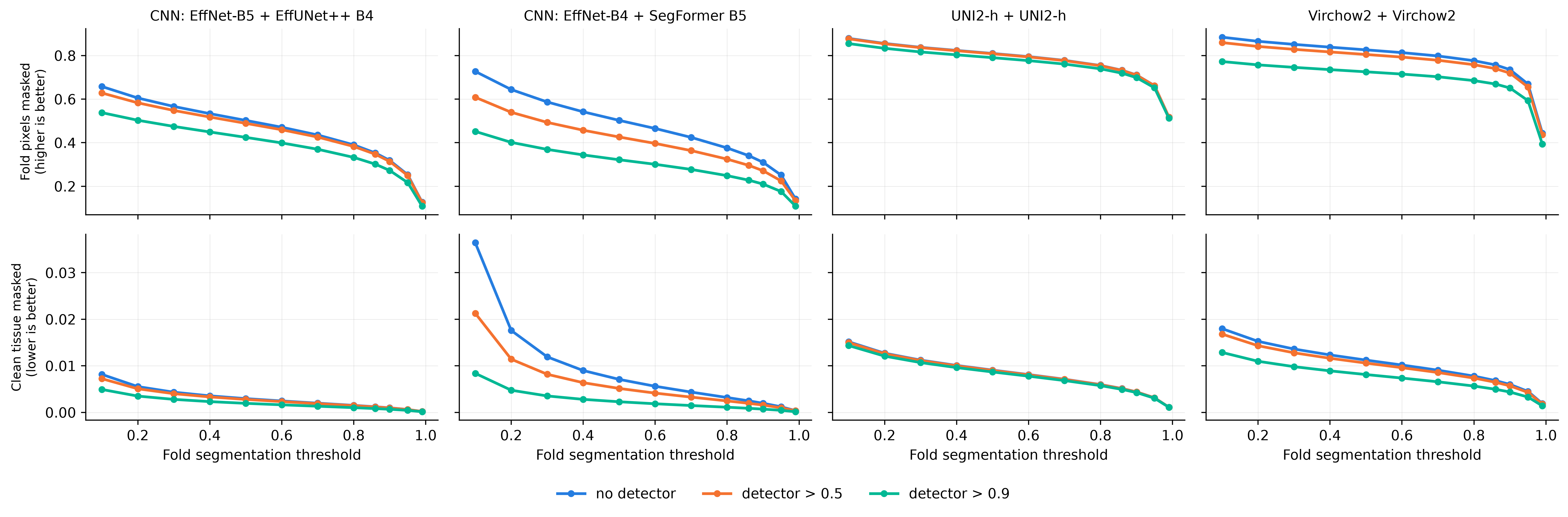}
    \caption{Threshold sweep evaluated on the tiles of the InterpolAI test set.}
    \label{fig:fold_threshold_sweep}
\end{figure}

This appendix looks at how the choice of the detection and segmentation threshold affects the pipeline for four \textit{Detect and Mask} combinations. Figure~\ref{fig:fold_threshold_sweep} shows, as a function of the threshold, (i) the fraction of fold pixels masked and (ii) the fraction of clean tissue masked. Each is shown with no detector, and with a detector applied at confidence thresholds of 0.5 and 0.9. 

\section{Prompt to add artifacts to the Lizard dataset}
\label{app:prompt_for_artifacts}
Synthetic artifacts were generated using Claude (Anthropic) via the prompt below, which defines the modeling parameters for each artifact type and the rules for assigning artifacts to patches.

\begin{promptbox}{Synthetic Artifact Generation}
Add realistic synthetic artifacts to $512 \times 512$ H\&E patches of the Lizard colon dataset (patches, nuclei labels, metadata CSV as input). Output the modified images, unchanged nuclei labels, a per-pixel artifact mask and an updated metadata CSV.

\medskip
Model absorbing effects in optical-density space ($\mathrm{OD} = -\log I$) so that layers stack as in real slides. Implement five artifacts:

\begin{enumerate}
    \item \textbf{Tissue fold:} thin curved band (10--28 px wide, 350--800 px long) where blurred, shifted neighbouring tissue is added to the original, with dark crease lines.
    \item \textbf{Pen mark:} typically blue or green marker; thin stroke (8--26 px wide, 350--800 px long) or small soft dab.
    \item \textbf{Out-of-focus:} a local irregular region (5--35\% of the patch) with defocus blur and slightly reduced contrast.
    \item \textbf{Air bubble:} one bubble with irregular outline, dark refractive rim, bright inner line and hazy interior.
    \item \textbf{Dark spot:} exactly one soft, out-of-focus, light-to-medium grey/brown smudge (never black).
\end{enumerate}

Add artifacts to 70\% of the patches of each source dataset. Patches that already contain a real artifact are left unchanged and counted towards the 70\%. Balance artifact types globally, avoid repeating a type within the same slide (except sometimes in consecutive patches), use one type per patch, and make the process reproducible through a seed.
\end{promptbox}

\end{document}